\documentclass[conference]{IEEEtran}
\IEEEoverridecommandlockouts
\usepackage{cite}
\usepackage{amsmath,amssymb}
\usepackage{booktabs}
\usepackage{array}
\usepackage{graphicx}
\usepackage[dvipsnames]{xcolor}
\usepackage{microtype}
\usepackage{float}
\floatstyle{ruled}
\newfloat{algorithm}{tbp}{loa}
\floatname{algorithm}{Algorithm}
\usepackage{url}
\usepackage{tikz}
\usetikzlibrary{arrows.meta,positioning,fit,calc,shapes.misc}
\usepackage[most]{tcolorbox}
\usepackage{flushend} 

\newcommand{\alignkg}{\textsc{AlignKG}}
\newcommand{\theorykg}{\textsc{TheoryKG}}
\newcommand{\practicekg}{\textsc{PracticeKG}}
\newcommand{\rel}[1]{\texttt{#1}}
\newcommand{\pt}{P$\rightarrow$T}
\newcommand{\tp}{T$\rightarrow$P}

\def\BibTeX{{\rm B\kern-.05em{\sc i\kern-.025em b}\kern-.08em
    T\kern-.1667em\lower.7ex\hbox{E}\kern-.125emX}}

\begin{document}

\title{Bridging Theory and Practice through LLM-Driven Knowledge Graph Construction}

\author{
\IEEEauthorblockN{\fontsize{10.5pt}{12pt}\selectfont%
Agnik Saha\textsuperscript{1},
Valerie L. Shalin\textsuperscript{2},
Lane Peterson Fronczek\textsuperscript{3},
Yaman Kumar Singla\textsuperscript{4},
Esra Akbas\textsuperscript{1},
Ugur Kursuncu\textsuperscript{1}
}
\IEEEauthorblockA{%
\textsuperscript{1}\textit{Georgia State University},
Atlanta, GA, USA \\
\textsuperscript{2}\textit{Wright State University},
Dayton, OH, USA \\
\textsuperscript{3}\textit{California Polytechnic State University},
San Luis Obispo, CA, USA \\
\textsuperscript{4}\textit{Media and Data Science Research Laboratory, Adobe},
Noida, Uttar Pradesh, India \\[2pt]
\{asaha8, eakbas1, ugur\}@gsu.edu,
valerie.shalin@wright.edu,
lfroncze@calpoly.edu,
ykumar@adobe.com
}
}
\maketitle

\begin{abstract}

Scholarly research and professional practice often describe related phenomena using different vocabularies, limiting knowledge transfer between the two communities. We introduce \textsc{AlignKG}, an ontology-guided framework for constructing and integrating scholarly and practitioner knowledge graphs (KGs). Using marketing as a testbed, \textsc{AlignKG} combines ontology-guided extraction, relation canonicalization, entity alignment, knowledge graph completion, and importance-weighted expert validation. Expert assessment of the evaluated ontology hierarchy yields 94.7\% correctness. Ontology-guided filtering improves triple precision by 4.0–6.8 percentage points across three baselines, while \textsc{AlignKG} achieves 63.7\% precision, outperforming the strongest ontology-filtered baseline by 3.9 percentage points. In bidirectional cross-source correspondence recovery, DistMult achieves Hits@10 of 57.2\% and 48.9\% for practice-to-theory and theory-to-practice retrieval, respectively, on the validation split. A domain expert assessment of scholarly and practice triples provides a human reference point for automated knowledge graph validation. These findings demonstrate the value of shared semantic constraints for integrating scholarly and practitioner knowledge, providing a foundation for the discovery and future validation of cross-source relationships.
\end{abstract}


\section{Introduction}
\label{sec:intro}

Knowledge-enhanced natural language processing (NLP) systems are increasingly used for retrieval, reasoning, and decision support in specialized domains, where reliability depends on consistent semantic grounding \cite{Ji2022,Kejriwal2019}. When related concepts are expressed differently across sources, such systems miss important connections or draw conclusions that are poorly aligned with domain knowledge \cite{banerjee2024cross,cheng2025easyea}. \emph{Terminology drift}, in which terms vary across related but siloed communities or change meaning over time, exacerbates the problem \cite{hamilton2016cultural,schlechtweg2019wind}. Knowledge graphs (KGs), which represent domain concepts as entities and their relations as typed edges, address this challenge by abstracting away from surface lexical forms and enabling principled integration of related knowledge across communities.


Knowledge-infused learning establishes the importance of explicit conceptual and relational knowledge in contextualizing data-driven AI models \cite{kursuncu2020knowledge,sheth2020shades}. Recent advances in LLM-driven KG construction enable scalable extraction and organization of domain knowledge through schema adaptation, relation canonicalization, and verification \cite{melnyk2022knowledge,anuyah2025automated,huang2025llms,drozdov2023compositional}. However, constructing a KG from heterogeneous textual sources does not necessarily resolve semantic differences between the communities that produce them \cite{chen2024sac,zhang2024extract,pan2025taxonomy,niu2025tree}. In particular, integrating scholarly and practitioner knowledge requires distinguishing equivalent concepts expressed through different terminology from complementary concepts that capture distinct perspectives on the same phenomenon.

We study this problem in \emph{scholarly--practitioner knowledge integration}, where semantic drift between research and practice limits the translation of findings into action and the consolidation of practical observations into theory. Marketing is a useful testbed \cite{Parvatiyar2021,Hunt2002}: academic marketing research has long struggled to be relevant and actionable \cite{Lilien2002,Jaworski2011,foltean2019bridging,arteaga2024across}, and theoretical constructs such as \emph{segmentation}, \emph{diffusion}, and \emph{brand equity} remain weakly connected to practitioner artifacts such as campaigns, channels, tactics, and KPIs. 
Consider scholarly research examining how perceived changes in brand values influence consumer reactions to brand acquisitions \cite{biraglia2023and}, and practitioner accounts describing how organizational incentives and the allocation of reputational costs influence corporate responsibility \cite{zadek2007path}. These sources address complementary aspects of brand-related decision-making through different conceptual perspectives. Integrating such knowledge requires preserving the distinctions between consumer perceptions and organizational practices while enabling the identification of potentially meaningful relationships between them.

We introduce \textsc{AlignKG}\footnote{%
Pipeline code and the marketing ontology:
\url{https://github.com/SWAN-AI/KG-Construction}
}, an ontology-guided framework for constructing and aligning scholarly and practitioner KGs under terminology drift (Fig.~\ref{fig:overview}). It first constructs \theorykg{} from academic marketing abstracts and \practicekg{} from practitioner articles, using one domain ontology and one canonical relation inventory so that the graphs are comparable by design. It then integrates them with an Align--Merge--Expand--Filter (AMEF) pipeline that aligns equivalent entities, merges the graphs, proposes new cross-source links with a KG embedding (KGE) model, and screens them with an LLM plausibility check. Because expert annotation is the bottleneck for validating conceptual KGs, the pipeline is paired with an importance-weighted cluster sampling strategy that targets frequent and structurally central graph regions.


Our contributions are three-fold: (i) A shared ontology-guided KG construction framework that establishes semantic consistency across scholarly and practitioner corpora through constrained extraction and relation canonicalization. (ii) A cross-source integration pipeline that distinguishes entity equivalence from relations between distinct concepts and evaluates bidirectional correspondence recovery. (iii) An entity importance-weighted sampling strategy that prioritizes frequently occurring and structurally central knowledge for targeted review, complemented by domain expert assessment of automated judgments.

\section{Related Work}
\label{sec:related}
\textbf{Ontology-constrained KG construction and alignment.}
Automatic KG construction has evolved from pipeline-based information extraction to generative and LLM-based extraction of entities, relations, and triples \cite{ye2022generative,melnyk2022knowledge}, with recent gains from schema adaptation, relation canonicalization, hierarchical construction, graph judging, and taxonomy guidance \cite{ye2023schema,anuyah2025automated,zhang2024extract,niu2025tree,huang2025llms,pan2025taxonomy}. Domain ontologies and KGs provide structured representations in business analytics, healthcare, science, and finance \cite{fahad2022cbiont,callahan2024pkt,dessi2025cskg,li2024findkg}. Entity-alignment methods identify correspondences across independently built KGs from lexical, semantic, and structural signals \cite{zeng2021entity,xiang2021ontoea,banerjee2024cross}, and LLM-based variants reduce the need for labeled seed pairs \cite{cheng2025easyea,chen2024llm4ea}. These methods target extraction quality, schema normalization, or \emph{equivalent}-entity alignment. Scholarly--practitioner integration also needs relations between concepts that remain distinct after alignment. Section~\ref{sec:integration} distinguishes such proposals from recovery of held-out correspondences.

\textbf{Cost-aware and reliable KG evaluation.}
Expert annotation is expensive and gold-standard KGs are usually incomplete. Earlier semantic computing research has explored semantically enriched human-computation workflows for large-scale linked-data management \cite{basharat2014semantically}. Classical ontology evaluation emphasizes correctness, completeness, coverage, and competency questions \cite{raad2015survey,amith2018assessing}. Gao et al.\ sample entity clusters for KG accuracy, with size-weighted and two-stage designs, unequal-probability estimators, and margin-of-error stopping \cite{gao2019efficient}. Zhang and Xiao put access frequency in place of size \cite{zhang2024novel}. Later estimators study reliability under sampling constraints \cite{marchesin2024efficient}, Bayesian credible intervals \cite{marchesin2025credible}, and the use of LLM outputs as strata rather than as accuracy labels \cite{marchesin2026strat}. LLM graph judges remain a scalable screen \cite{huang2025llms}. Our Entity Importance Score (EIS) combines document frequency, degree, and PageRank. The sampler follows this design family and is used to prioritize frequent, central entities for expert review. Its purpose is to allocate review effort.

\section{Methodology}
\label{sec:methodology}
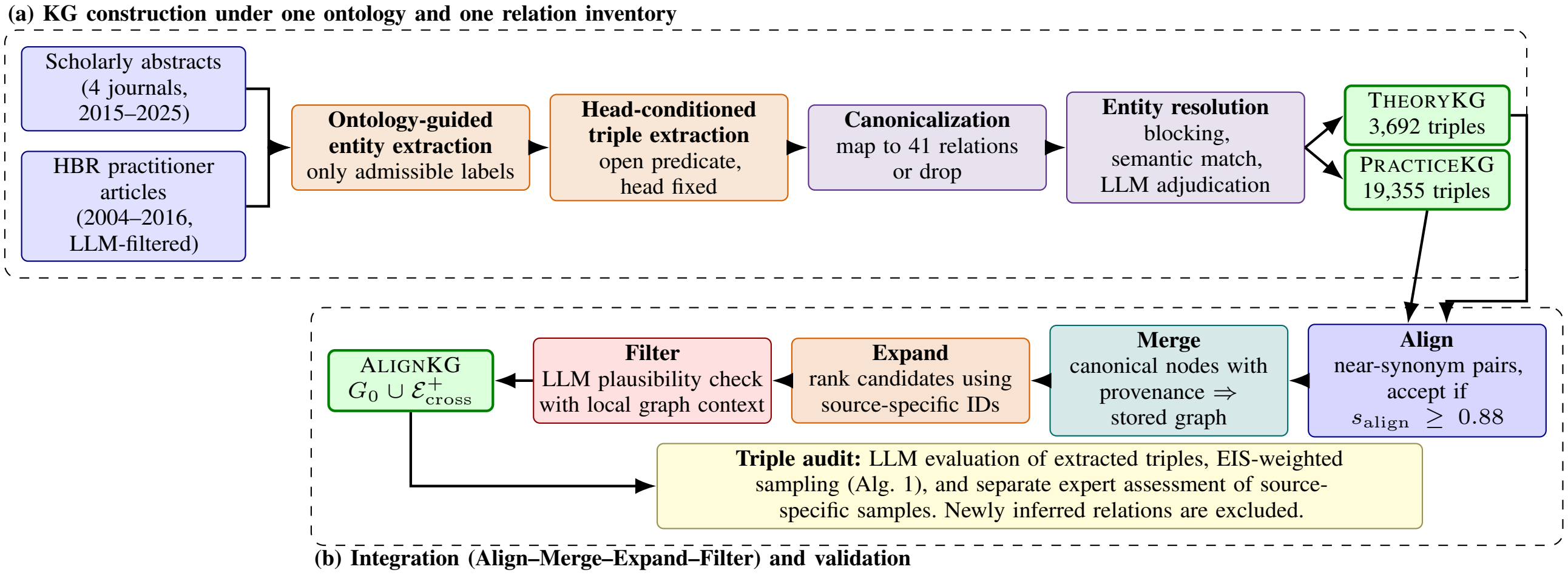
\begin{figure*}[!t]
\centering
\definecolor{figorange}{RGB}{214,96,0}
\definecolor{figviolet}{RGB}{92,48,140}
\definecolor{figteal}{RGB}{0,110,110}
\begin{tikzpicture}[
  font=\scriptsize,
  >=Latex,
  node distance=4pt and 6pt,
  stage/.style={draw, rounded corners=2pt, align=center, inner sep=2pt,
                minimum height=0.72cm, text width=2.45cm},
  src/.style={draw, rounded corners=2pt, align=center, inner sep=2pt,
              minimum height=0.48cm, text width=2.3cm, fill=blue!12, draw=blue!50!black},
  kg/.style={draw, rounded corners=2pt, align=center, inner sep=2pt,
             minimum height=0.5cm, text width=1.65cm, thick, fill=green!14, draw=green!50!black},
  grp/.style={draw, dashed, rounded corners=4pt, inner sep=5pt, fill=none},
  labtop/.style={font=\scriptsize\bfseries, anchor=south west, inner sep=1pt},
  labbot/.style={font=\scriptsize\bfseries, anchor=north west, inner sep=1pt},
  arr/.style={->, thick}
]
\node[src] (s1) {Scholarly abstracts\\(4 journals, 2015--2025)};
\node[src, below=6pt of s1] (s2) {HBR practitioner articles\\(2004--2016, LLM-filtered)};
\coordinate (smid) at ($(s1.east)!0.5!(s2.east)$);
\node[stage, right=14pt of smid, fill=figorange!16, draw=figorange] (c1)
  {\textbf{Ontology-guided}\\\textbf{entity extraction}\\only admissible labels};
\node[stage, right=of c1, fill=figorange!16, draw=figorange] (c2)
  {\textbf{Head-conditioned}\\\textbf{triple extraction}\\open predicate, head fixed};
\node[stage, right=of c2, fill=figviolet!14, draw=figviolet] (c3)
  {\textbf{Canonicalization}\\map to 41 relations\\or drop};
\node[stage, right=of c3, fill=figviolet!14, draw=figviolet] (c4)
  {\textbf{Entity resolution}\\blocking, semantic match,\\LLM adjudication};
\node[kg, right=12pt of c4.east, yshift=10pt] (tkg) {\theorykg{}\\3{,}692 triples};
\node[kg, right=12pt of c4.east, yshift=-10pt] (pkg) {\practicekg{}\\19{,}355 triples};

\draw[arr] (s1.east) -- ++(7pt,0) |- (c1.west);
\draw[arr] (s2.east) -- ++(7pt,0) |- (c1.west);
\draw[arr] (c1) -- (c2);
\draw[arr] (c2) -- (c3);
\draw[arr] (c3) -- (c4);
\draw[arr] (c4.east) -- (tkg.west);
\draw[arr] (c4.east) -- (pkg.west);

\node[grp, fit=(s1)(s2)(c1)(c4)(tkg)(pkg),
      label={[labtop]north west:(a) KG construction under one ontology and one relation inventory}] (g1) {};

\node[stage, anchor=north, fill=blue!16, draw=blue!55!black] at ($(pkg.south |- g1.south)+(0,-14pt)$) (i1)
  {\textbf{Align}\\near-synonym pairs,\\accept if $s_{\mathrm{align}}\geq 0.88$};
\node[stage, left=of i1, fill=figteal!16, draw=figteal] (i2)
  {\textbf{Merge}\\canonical nodes with\\provenance $\Rightarrow$ stored graph};
\node[stage, left=of i2, fill=figorange!18, draw=figorange] (i3)
  {\textbf{Expand}\\rank candidates using\\source-specific IDs};
\node[stage, left=of i3, fill=red!12, draw=red!55!black] (i4)
  {\textbf{Filter}\\LLM plausibility check\\with local graph context};
\node[kg, left=12pt of i4] (akg) {\alignkg{}\\$G_0\cup\mathcal{E}^{+}_{\mathrm{cross}}$};
\node[stage, below=4pt of $(i3.south)!0.5!(i2.south)$, anchor=north, text width=8.2cm, minimum height=0.42cm, fill=yellow!18, draw=yellow!50!black] (v)
  {\textbf{Triple audit:} LLM evaluation of extracted
triples, EIS-weighted sampling (Alg.~\ref{alg:wcs}),
and separate expert assessment of source-specific
samples. Newly inferred relations are excluded.};

\draw[arr] (tkg.east) -- ++(5pt,0) |- ($(i1.north)+(6pt,7pt)$) -- ($(i1.north)+(6pt,0)$);
\draw[arr] (pkg.south) -- ($(i1.north)+(-6pt,0)$);
\draw[arr] (i1) -- (i2);
\draw[arr] (i2) -- (i3);
\draw[arr] (i3) -- (i4);
\draw[arr] (i4) -- (akg);
\draw[arr] (akg.south) |- (v.west);

\node[grp, fit=(i1)(i4)(akg)(v),
      label={[labbot]south west:(b) Integration (Align--Merge--Expand--Filter) and validation}] (g2) {};
\end{tikzpicture}
\caption{Overview of \alignkg{}. (a)~Extraction under
one ontology and one relation inventory. (b)~Align--
Merge--Expand--Filter and EIS-weighted expert review.
The triple correctness evaluation excludes newly
inferred cross-source relations.}
\label{fig:overview}
\end{figure*}

\alignkg{} constructs a knowledge graph that connects scholarly and practitioner knowledge in three stages (Fig.~\ref{fig:overview}): (i)~curation of a scholarly and a practitioner corpus, (ii)~construction of \theorykg{} and \practicekg{} under a shared ontology and relation inventory, and (iii)~integration, with alignment, correspondence recovery, and novel cross-source proposal kept distinct, followed by validation.

\subsection{Data Sources}
\label{sec:data_sources}
For each of the \emph{Journal of Marketing}, \emph{Journal of Marketing Research}, \emph{Journal of Consumer Research}, and \emph{Marketing Science}, we kept the first 100 records that Crossref returned for 2015--2025, 400 in total. This convenience sample includes non-research items such as indexes and commentaries. Extraction uses the 318 records with an abstract (84, 93, 61, and 80, respectively). The available \emph{Harvard Business Review} (HBR) collection spans 2004--2016 and contains approximately 178{,}000 sentences. The two publication periods overlap only in 2015--2016. Technological shifts and innovation cycles may therefore contribute to differences between the graphs. Each HBR window is passed through \texttt{Meta-Llama-3-8B-Instruct} with deterministic decoding, which drops boilerplate and replaces pronouns with inferred referents; empty windows are discarded.

\subsection{KG Construction}
\label{sec:construction}
Both KGs are built independently but constrained by the same ontology and canonical relation inventory (Table~\ref{tab:relations}), so that their entities and relations are comparable before alignment.

\subsubsection{Ontology Design}
\label{sec:ontology}
The ontology defines admissible marketing entities and their hierarchy, suppressing generic extractions such as ``customers,'' ``strategy,'' or ``performance'' when their domain role is unclear. It has three layers (Fig.~\ref{fig:ontology}): a \emph{term layer} with the root concept \emph{Marketing}; a \emph{frame layer} (levels 2--3) of classes and \rel{IsA} hierarchies such as \emph{Advertising campaigns} $\rightarrow$ \emph{Advertising} and \emph{Business-to-business} $\rightarrow$ \emph{Marketing by target group}; and an \emph{instance layer} that populates classes with specific concepts (\emph{affiliate marketing}, \emph{behavioral targeting}, \emph{conversion rate optimization}). We build it by traversing Wikipedia's marketing category graph and aligning candidates with American Marketing Association special interest groups and \emph{Journal of Business Research} topic lists \cite{AMA_SIGs,JBR_Topics}, which provide professional and scholarly validation of coverage. A candidate category is retained when its sentence-transformer similarity to the domain-reference concepts is at least~0.72. Retained categories were manually refined to remove noisy, overly broad, or domain-irrelevant nodes. The saved tree has 23 top-level categories and 211 classes. Extraction names 20 Level-2 categories, plus the root \emph{Marketing}: Advertising, Brand management, Consumer behaviour, Customer relationship management, Distribution (marketing), Market research, Marketing by country, Marketing by industry, Marketing by medium, Marketing by target group, Marketing occupations, Marketing organizations, Marketing people, Marketing software, Marketing techniques, Pricing, Product management, Promotion and marketing communications, Sales, and Types of marketing. Works about marketing, Marketing education, and Marketing strategy remain in the tree and are not extraction labels. The threshold 0.72 is similarity to the AMA and JBR reference concepts, and it is not tuned on triple labels. Ontology quality is assessed by expert correctness assessment (CA) of parent--child edges \cite{brank2005survey,raad2015survey}: for each edge the expert sees an LLM-generated definitional context for both concepts, marks the edge correct or incorrect, and may propose a more appropriate relation type.

\begin{figure}[!t]
\centering
{\scriptsize
\setlength{\tabcolsep}{3pt}
\renewcommand{\arraystretch}{1.15}
\begin{tabular}{@{}
>{\centering\arraybackslash}p{0.31\linewidth}
>{\centering\arraybackslash}p{0.33\linewidth}
>{\centering\arraybackslash}p{0.31\linewidth}@{}}

\toprule
\multicolumn{3}{c}{\textbf{Marketing}} \\
\midrule

\textbf{Marketing by country} &
\textbf{Marketing by target group} &
\textbf{Advertising} \\[2pt]

$\uparrow$ \rel{IsA} &
$\uparrow$ \rel{IsA} &
$\uparrow$ \rel{IsA} \\[2pt]

Marketing companies by country &
Business-to-business &
Advertising campaigns; Advertising people \\

\midrule
\multicolumn{3}{@{}p{0.98\linewidth}@{}}{
\textbf{Example instances:} Authentic Brands Group,
Brand Institute, ad rotation, affiliate marketing,
behavioral targeting, and named campaigns in the
source snapshot.
} \\
\bottomrule
\end{tabular}}
\caption{Partial hierarchy of the marketing ontology.
Upward arrows represent \rel{IsA} relationships between
child and parent categories. The ontology contains
23 top-level categories, of which 20 are used for
entity extraction.}
\label{fig:ontology}
\end{figure}

Table~\ref{tab:relations} is the closed inventory: the family counts sum to 41, and those names are the predicates retained after canonicalization. The list follows ConceptNet \cite{Speer2017}, plus the Business family. It has no predicate for moderates, mediates, operationalizes, is measured by, or signed influence, so those claims are stored under a coarser relation such as \rel{Causes} or \rel{AssociatedWith}. \rel{SAME\_AS} is an equivalence link used in entity resolution and is outside the 41.

\begin{table}[!t]
\caption{Canonical relation inventory shared by \theorykg{} and \practicekg{}. The enumerated total is 41 relations in eight families.}
\label{tab:relations}
\centering
\scriptsize
\setlength{\tabcolsep}{3pt}
\begin{tabular}{@{}>{\raggedright\arraybackslash}p{0.2\linewidth}>{\raggedright\arraybackslash}p{0.72\linewidth}c@{}}
\toprule
\textbf{Family} & \textbf{Relations} & \textbf{\#} \\
\midrule
Causal & \rel{Causes}, \rel{CausesDesire}, \rel{LeadsTo}, \rel{MotivatedByGoal}, \rel{Entails}, \rel{HasPrerequisite} & 6 \\
Taxonomic & \rel{IsA}, \rel{InstanceOf}, \rel{DefinedAs}, \rel{SimilarTo}, \rel{DistinctFrom}, \rel{Synonym}, \rel{Antonym} & 7 \\
Part--whole & \rel{PartOf}, \rel{HasA}, \rel{MadeOf}, \rel{HasSubevent}, \rel{HasFirstSubevent}, \rel{HasLastSubevent} & 6 \\
Attributional & \rel{HasProperty}, \rel{NotHasProperty}, \rel{HasContext}, \rel{ImportantTo}, \rel{MannerOf}, \rel{SymbolOf} & 6 \\
Capability, intent & \rel{CapableOf}, \rel{NotCapableOf}, \rel{Desires}, \rel{NotDesires} & 4 \\
Spatial & \rel{AtLocation}, \rel{LocatedNear} & 2 \\
Functional & \rel{UsedFor}, \rel{UsedBy}, \rel{ReceivesAction}, \rel{DerivedFrom}, \rel{CreatedBy} & 5 \\
Business & \rel{OwnedBy}, \rel{BelongsTo}, \rel{HasType}, \rel{HasCollaborator}, \rel{AssociatedWith} & 5 \\
\midrule
Total & Enumerated inventory & 41 \\
\bottomrule
\end{tabular}
\end{table}

\subsubsection{Triple Extraction}
\label{sec:triple_extraction}
Long practitioner articles are first segmented by \emph{semantic chunking}, which groups neighboring sentences by embedding similarity and starts a new chunk when the local topic shifts \cite{wang2025document}; abstracts are processed whole. For each chunk, \texttt{Meta-Llama-3-8B-Instruct} first identifies entity mentions that match ontology labels or semantically compatible descendants (Fig.~\ref{fig:prompts}, top); unsupported, generic, or out-of-domain mentions are filtered before relation extraction. Given a validated entity $h$, we perform \emph{head-conditioned} extraction: $h$ is fixed as the head and the model is asked only for a relation $r$ and a tail $t$ supported by the chunk (Fig.~\ref{fig:prompts}, bottom). The prompt is augmented with the most similar ConceptNet triples for $h$, retrieved by embedding similarity with \texttt{all-MiniLM-L6-v2}, as structural demonstrations; they are not evidence, and every extracted triple must remain supported by the source text. Generation is deterministic (\texttt{do\_sample=False}). The extraction prompt does not paste the inventory into the instruction, so the model can emit a predicate outside the 41 names. For example, it emits \emph{hasrelation} and case variants such as \emph{hasproperty}. Those strings are not stored as edges. They enter the canonicalization stage.

\begin{figure}[!t]
\centering
\begin{tcolorbox}[colback=gray!6,colframe=black!70,boxrule=0.4pt,arc=1.5pt,left=3pt,right=3pt,top=2pt,bottom=2pt,fontupper=\scriptsize]
\textbf{Entity extraction.} From the text below, extract high-quality, meaningful entities that match the following labels: \{\emph{20 Level-2 categories, plus Marketing}\}. Use \textbf{only} the labels provided; do not create new labels. An entity must be a specific, relevant phrase from the text; avoid generic words or repeated label names. Include only labels for which entities were found. Extract entities exactly as they appear. Return a JSON object mapping each label to a list of entities, with no explanations. \\[2pt]
\textbf{Head-conditioned triple extraction.} Input text: \{\emph{chunk}\}. Target head entity: \{\emph{entity}\}. Structural examples: \{\emph{similar ConceptNet triples}\}. Extract triples about the target head that the input text supports. Each triple uses the target entity as head. Return one triple per line as (head, relation, tail).
\end{tcolorbox}
\caption{Condensed extraction prompts. We omit the chat wrapper and list the 20 category names in Section~\ref{sec:ontology}. The chunk, head, and retrieved ConceptNet examples vary by input. Canonicalization enforces Table~\ref{tab:relations} after generation. The full prompts are in the code repository.}
\label{fig:prompts}
\end{figure}

\subsubsection{Relation Canonicalization}
\label{sec:canonical}
Canonicalization is the stage that enforces the inventory \cite{zhang2024extract}. Predicates already in Table~\ref{tab:relations} are kept. Every other string is given a definition from its triple, retrieved against the inventory by embedding similarity, and checked by the LLM for semantic equivalence and direction. For example, a generic predicate such as \emph{hasrelation} requires contextual evidence for a more specific mapping. A failed or direction-changing match is discarded. Schema enrichment is off, so an unmatched string is not added to the inventory. This stage is what reduces the open predicate set---more than 1{,}300 raw labels on this corpus---to the relations stored in the graphs: 37 in \theorykg{} and all 41 in \practicekg{}.

\subsubsection{Entity Resolution}
Entity resolution removes within-source redundancy due to lexical variation, abbreviation, pluralization, and terminology drift. Lexical blocking followed by semantic similarity yields candidate pairs efficiently \cite{papadakis2020blocking}; high-confidence pairs are merged with \rel{SAME\_AS}, ambiguous pairs are adjudicated by the LLM, and connected components over \rel{SAME\_AS} links define canonical entity clusters. The procedure merges variants such as ``ad campaign,'' ``advertising campaign,'' and ``marketing campaign.'' Section~\ref{sec:res_graphs} reports the degree of the graphs after this step.

\subsection{KG Integration: Align--Merge--Expand--Filter}
\label{sec:integration}
\emph{Alignment} identifies equivalent entities. \emph{Correspondence recovery} tests whether a model can retrieve a held-out counterpart when both endpoints have known alignments. \emph{Link proposal} suggests a relation between distinct concepts. Table~\ref{tab:kge} evaluates correspondence recovery alone.

\subsubsection{Align}
Because both KGs share the relation inventory, alignment concerns entities. For $e_T\in$ \theorykg{} and $e_P\in$ \practicekg{},
\begin{equation}
s_{\mathrm{align}}(e_T,e_P)=\lambda\,\mathrm{Cos}(e_T,e_P)+(1-\lambda)\,\mathrm{Lex}(e_T,e_P),
\end{equation}
where $\mathrm{Cos}$ is Sentence-BERT cosine similarity \cite{reimers2019sbert}. $\mathrm{Lex}(a,b)$ clips $0.65\,R_{\mathrm{sort}}(a,b)+0.35\,J(a,b)+b_{\mathrm{acr}}(a,b)$ to $[0,1]$: $R_{\mathrm{sort}}$ is a token-sort ratio, $J$ is token Jaccard over content tokens of length at least three, and $b_{\mathrm{acr}}=0.10$ when the acronyms coincide. We use $\lambda=0.65$ and accept pairs with $s_{\mathrm{align}}\geq 0.88$, favoring precision because alignment errors propagate into later stages; a sweep over $\lambda\in\{0.50,\dots,0.80\}$ and thresholds in $\{0.84,\dots,0.92\}$ showed this setting to balance quality and coverage. Before scoring, we require a shared content token. We then assign matches greedily, allowing at most one counterpart per entity. This reduces comparison cost but limits recall. For example, \emph{purchase intent} and \emph{purchase intention} qualify for scoring, whereas \emph{customer churn} and \emph{client attrition} share no token. Semantic scoring cannot recover pairs excluded at this step.

\subsubsection{Merge}
The stored graph rewrites each accepted pair to one canonical node and keeps the theory mention and the practice mention as provenance. Unaligned entities keep a single-source identifier. Edges move onto the canonical endpoints. If the two sources assert different triples, both are kept and each keeps its source; exact duplicates and self-loops are removed. Merge adds no predicate that was absent from both source graphs. Call the collapsed graph $G_0=(V_0,E_0)$.

\subsubsection{Expand}
\label{sec:expand}
Let $A$ denote accepted alignments. For triples drawn respectively from \theorykg{} and \practicekg{}, a correspondence requires a shared predicate and aligned heads and tails,
\begin{equation}
\mathcal{S}=\{((h_T,r,t_T),(h_P,r,t_P)):(h_T,h_P),(t_T,t_P)\in A\}.
\label{eq:corr}
\end{equation}
We train the ranker on the two source graphs with distinct source identifiers before node collapse. The merged graph $G_0$ serves as a storage representation. We remove both member triples of every validation correspondence before training. A query $(h_P,r,?)$ ranks all theory entities against target $t_T$, and $(h_T,r,?)$ ranks all practice entities against $t_P$.

The two representations serve different purposes. In $G_0$, the two heads in Eq.~\eqref{eq:corr} share one identifier, as do the two tails. Once duplicate edges are removed, the pair of triples can become a single edge. Retaining the source identifiers for ranking lets us specify which source provides the query and which provides the target. Removing both triples prevents either member of the pair from serving as a direct training example. The alignments still define which pairs qualify for evaluation, so this protocol cannot measure how often Align misses equivalent entities.

\begin{figure}[!t]
\centering
\begin{tcolorbox}[colback=blue!2,colframe=blue!45!black,boxrule=0.5pt,arc=1pt,left=3pt,right=3pt,top=3pt,bottom=3pt,fontupper=\scriptsize]
\textbf{1. Held-out correspondence.} Both triples use \rel{UsedFor}. Assume Align accepts the head pair and the tail pair. Remove both triples before training.

\smallskip
{\setlength{\tabcolsep}{3pt}%
\begin{tabular}{@{}>{\raggedright\arraybackslash}p{0.18\linewidth}>{\raggedright\arraybackslash}p{0.76\linewidth}@{}}
\toprule
Source & Triple \\
\midrule
Theory & (advertising campaign, \rel{UsedFor}, brand awareness) \\
Practice & (ad campaign, \rel{UsedFor}, awareness of the brand) \\
\bottomrule
\end{tabular}}

\smallskip
\textbf{2. Retrieve the other source's tail.} The head stays in its own graph. Ranks are illustrative, not measured.

\smallskip
{\setlength{\tabcolsep}{2pt}%
\begin{tabular}{@{}>{\raggedright\arraybackslash}p{0.13\linewidth}>{\raggedright\arraybackslash}p{0.58\linewidth}>{\raggedright\arraybackslash}p{0.24\linewidth}@{}}
\toprule
 & Query, then gold tail & Rank \\
\midrule
\pt{} & (ad campaign, \rel{UsedFor}, ?)\newline gold: brand awareness & 4; hit, $1/4$ \\
\addlinespace[2pt]
\tp{} & (advertising campaign, \rel{UsedFor}, ?)\newline gold: awareness of the brand & 12; miss, $1/12$ \\
\bottomrule
\end{tabular}}
\end{tcolorbox}
\caption{Illustration of bidirectional cross-source
correspondence recovery. A pair of corresponding
triples is held out before training, and the target
entity is ranked in each retrieval direction.}
\label{fig:correspondence}
\end{figure}

Figure~\ref{fig:correspondence} applies Eq.~\eqref{eq:corr} to one hypothetical pair. Switching from \pt{} to \tp{} changes which campaign is the query and which graph supplies the candidate purposes. It does not reverse \rel{UsedFor}, so success in both directions would not show that the ranker can detect a reversed predicate.

TransE, DistMult, and RotatE \cite{bordes2013transe,yang2015distmult,sun2019rotate} are trained 
using Adam with a learning rate of $10^{-3}$, the sLCWA loop, embedding dimension 200, 100 epochs, batch size 1{,}024, and a random seed of 42. Inverse triples are not generated. 
We train the KGE models on two source graphs. For bidirectional cross-source evaluation, we
reserve 180 matched triple pairs and exclude both
member triples of each pair from KGE training
to prevent information leakage. The correspondence set $\mathcal{S}$ consists of 180 matched triple pairs.
DistMult is selected according to the mean reciprocal rank (MRR) across the two retrieval directions. The results reported in Table~\ref{tab:kge} correspond to the model selection validation split; no independent test performance is reported.
DistMult's symmetric scoring function limits its ability to distinguish directional relations such as \rel{Causes} and \rel{IsA} \cite{yang2015distmult}.

\subsubsection{Filter}
\label{sec:filter}
High-scoring candidate relations generated by the KGE models are screened using \texttt{Meta-Llama-3-8B-Instruct}, incorporating the local neighborhood of each candidate entity to assess semantic plausibility [16]. Candidate relations that pass this screening constitute \(E_{\mathrm{cross}}^{+}\), extending the merged graph as \(G_{\mathrm{ALIGN}}=G_0\cup E_{\mathrm{cross}}^{+}\). These inferred relations represent candidate knowledge connections rather than independently verified facts. The present evaluation focuses on cross-source correspondence recovery and triple correctness, and does not separately quantify the number and independent correctness of newly inferred relations.




\subsubsection{Illustrative Example of Cross-Source Integration}
\theorykg{} records consumer reactions associated with \emph{brand values}, while \practicekg{} records reputation costs associated with \emph{brand management}. The two phrases share a token and remain distinct concepts. A ranker can propose (\emph{brand values}, \rel{AssociatedWith}, \emph{brand management}), and Filter can screen that candidate. The triple is illustrative. It is not a reported Filter output, and it was not expert-labeled.

\subsection{Validation}
\label{sec:validation}

\subsubsection{Automated Judging}
For a judged set of $N$ triples, precision is computed
as $N_c/N$, where $N_c$ denotes the number of triples
accepted by the LLM judge. The triple correctness
evaluation excludes newly inferred cross-source
relations generated during expansion. The sampling
experiment specifies GPT-4 as the automated judge.
The equivalence of the judging protocols and
correctness criteria across the construction and
sampling evaluations could not be independently
established.

\subsubsection{Expert Validation with EIS-Weighted Cluster Sampling}

\begin{algorithm}[!t]
\caption{EIS-weighted cluster sampling (WCS)}
\label{alg:wcs}
\footnotesize
\textbf{Inputs} Entity clusters $\mathcal C(e)$,
batch size $B=25$, per-draw cap $m=5$,
and stopping threshold $\epsilon=0.05$.\\
1. Normalize EIS weights. Initialize the reviewed
set $U=\emptyset$ and margin $d=\infty$.\\
2. \textbf{While} $d>\epsilon$ and unseen triples
remain, initialize $S=\emptyset$.\\
\hspace*{1em}2a. Draw clusters according to EIS
weights and uniformly sample up to $m$ unseen
triples per draw until $|S|\geq B$ or the pool
is exhausted. Exclude triples in $U\cup S$.\\
\hspace*{1em}2b. Obtain LLM-judge labels for $S$
and update $U\gets U\cup S$.\\
\hspace*{1em}2c. Compute the cumulative acceptance
rate $\hat p$ and update
$d\gets1.96\sqrt{\hat p(1-\hat p)/|U|}$.\\
3. Return $U$, $\hat p$, and $d$.
\end{algorithm}
Marketing triples encode conceptual, strategic, and
causal claims that require contextual assessment,
making exhaustive expert annotation costly. We
therefore define an \emph{Entity Importance Score}
(EIS), inspired by the Semantic Brand Score
\cite{colladon2018semantic}, to prioritize frequent
and structurally central entities:
\begin{equation}
\mathrm{EIS}(e)=\alpha\,u(\mathrm{df}(e))
+\beta\,u(\deg(e))
+\gamma\,\widetilde{\mathrm{PR}}(e),
\end{equation}
where $u(x)$ denotes the min--max normalization of
$\log(1+x)$, $\mathrm{df}(e)$ is the number of source
documents mentioning $e$, $\deg(e)$ is its number
of distinct neighbors, and
$\widetilde{\mathrm{PR}}(e)$ denotes its normalized
PageRank \cite{brin1998anatomy}. The available
sampling records do not specify the exact PageRank
rescaling procedure. We set
$\alpha=\beta=\gamma=1/3$ to give equal weight to
the three complementary importance signals.
EIS determines review priority without estimating
triple correctness.

Weighted cluster sampling (WCS, Algorithm~\ref{alg:wcs})
adapts entity-cluster sampling
\cite{gao2019efficient,zhang2024novel} by weighting
clusters with EIS. Random cluster sampling (RCS)
selects clusters uniformly, while simple random
sampling (SRS) selects individual triples uniformly.
We compare these strategies on an earlier graph
containing 7{,}906 triples extracted exclusively
from scholarly abstracts before final relation
canonicalization. We use a batch size of $B=25$,
a per-draw cap of $m=5$ for cluster sampling,
and a random seed of 42.

Separately, expert assessment uses source-specific
samples from scholarly and practitioner graphs
to examine agreement between automated and
human judgments.

\subsubsection{Statistical Considerations}
We compute the nominal Wald margin after each
batch and terminate sampling when $d\leq0.05$.
Since $\hat p(1-\hat p)\leq0.25$, the maximum
nominal sample requirement is 385 observations
before accounting for batch boundaries. Higher
acceptance rates can trigger earlier stopping.
Unequal inclusion probabilities and within-cluster
dependence preclude interpreting this margin as
a design-adjusted confidence bound
\cite{gao2019efficient}. We therefore report
descriptive sample acceptance rates without
inferring comparative sampling efficiency or
graph-wide correctness.

\section{Experimental Results}
\label{sec:results}
\subsection{Ontology Quality}
\label{sec:res_ontology}
A marketing domain expert assessed $N=57$ parent--child edges of the refined ontology. Correctness was high, $\mathrm{CA}=54/57=0.947$ (Wilson 95\% CI 0.856--0.982). One edge was judged incorrect and two were flagged as relation-type mismatches rather than structural errors (the expert preferred a different relation type for an otherwise valid edge). These 57 edges are the extraction hierarchy. The rate is their correctness, not a coverage score for the 211-class tree.

\subsection{Source Graphs}
\label{sec:res_graphs}
\theorykg{} contains 3{,}692 triples over 2{,}672 entities and 37 inventory relations; \practicekg{} contains 19{,}355 triples over 19{,}609 entities and all 41 relations. \practicekg{} is dominated by attributional and action-oriented relations (\rel{HasProperty} 1{,}991, \rel{AssociatedWith} 1{,}987, \rel{ReceivesAction} 1{,}687, \rel{InstanceOf} 1{,}404 triples), whereas causal relations (\rel{LeadsTo}, \rel{Causes}) form a much larger share of \theorykg{} (16.6\% versus 4.6\% of triples). Average total degree $2|E|/|V|$ is 2.76 in \theorykg{} and 1.97 in \practicekg{}. \practicekg{} has more entities than triples, so a \tp{} query searches the larger set.

The difference in relation frequencies also affects how the integrated graph should be read. A scholarly abstract may summarize a causal claim in one sentence, whereas a practitioner article can describe multiple actions and properties before discussing their consequences. The reported percentages count extracted triples. A long article can therefore contribute many observations, and the denominator differs from a count of documents or distinct claims. 
These distributions characterize the relational structures of the extracted knowledge across the two sources rather than document-level thematic prevalence.

\subsection{Bidirectional Cross-Source Correspondence Recovery}
\label{sec:res_expand}
Table~\ref{tab:kge} compares three models on held-out correspondences (Eq.~\ref{eq:corr}). DistMult achieves the highest Hits@10 and MRR in both directions. It retrieves the correct counterpart among the first ten candidates for 57.2\% of practice-to-theory (\pt{}) queries and 48.9\% of theory-to-practice (\tp{}) queries.

\begin{table}[!t]
\caption{Held-out correspondence recovery on the model selection split. H@10 denotes Hits@10 (\%). MRR is mean reciprocal rank.}
\label{tab:kge}
\centering
\scriptsize
\setlength{\tabcolsep}{5pt}
\begin{tabular}{@{}lcccc@{}}
\toprule
\textbf{Model} & \textbf{\pt{} H@10} & \textbf{\pt{} MRR} & \textbf{\tp{} H@10} & \textbf{\tp{} MRR} \\
\midrule
TransE   & 21.1 & 0.091 & 17.2 & 0.074 \\
DistMult & \textbf{57.2} & \textbf{0.241} & \textbf{48.9} & \textbf{0.196} \\
RotatE   & 26.7 & 0.108 & 22.2 & 0.093 \\
\bottomrule
\end{tabular}
\end{table}

The candidate pool grows from 2{,}672 theory entities for \pt{} to 19{,}609 practice entities for \tp{}. With one designated target, uniform random ranking would yield Hits@10 of 0.37\% and 0.05\%, respectively. The larger pool and lower average degree of \practicekg{} may contribute to the directional difference. These scores provide no estimate of the precision of novel links accepted by Filter.

Hits@10 captures whether a reader would see the target on a ten-item list. MRR gives greater weight to placing the target near the top. For example, moving a target from fourth to first leaves Hits@10 unchanged but raises its reciprocal rank from 0.25 to 1. DistMult leads on both measures, with MRR of 0.241 for \pt{} and 0.196 for \tp{}. 
These results demonstrate DistMult's relative effectiveness in ranking designated cross-source counterparts within the evaluated candidate pools.

\subsection{Triple Precision and Baseline Comparison}
\label{sec:res_precision}
All systems are run on the same corpora and scored by the same GPT-4.1-mini protocol. Baselines are re-implemented with Llama-3-8B. \emph{AutoKG} \cite{chen2023autokg} extracts keywords and stores weighted associations. \emph{SAC-KG} \cite{chen2024sac} uses a generator--verifier--pruner loop and has no cross-source stage. \emph{EDC} \cite{zhang2024extract} canonicalizes predicates inside a local schema and does not constrain entities with our ontology. Each baseline is also run with our ontology-constrained entity filtering. 
The evaluated graph consists of 20,729 unique triples obtained after duplicate and self-loop
removal, entity alignment, and graph merging. Of these, 13,208 are judged correct, providing a precision of 63.7\%, 3.9 points above ontology-filtered EDC (see Table~\ref{tab:benchmark}). This evaluation excludes newly proposed cross-source relations.

\begin{table}[!t]
\caption{LLM-judged precision (\%). For a baseline, $\Delta$ is the change from adding ontology filtering. For \alignkg{}, $\Delta$ is the gap to ontology-filtered EDC. These rows are judge scores, not expert precision. This excludes newly inferred cross-source relations.}
\label{tab:benchmark}
\centering
\scriptsize
\setlength{\tabcolsep}{4pt}
\begin{tabular}{@{}lccc@{}}
\toprule
\textbf{Method} & \textbf{Ont.} & \textbf{Prec.} & $\boldsymbol{\Delta}$ \\
\midrule
AutoKG & No  & 42.0 & -- \\
AutoKG & Yes & 48.0 & +6.0 \\
SAC-KG & No  & 54.0 & -- \\
SAC-KG & Yes & 58.0 & +4.0 \\
EDC    & No  & 53.0 & -- \\
EDC    & Yes & 59.8 & +6.8 \\
\midrule
\alignkg{} & Yes & \textbf{63.7} & \textbf{+3.9} \\
\bottomrule
\end{tabular}
\end{table}

Holding each baseline fixed, ontology filtering raises judge precision by 6.0 points for AutoKG, 4.0 for SAC-KG, and 6.8 for EDC. 
The 3.9 percentage-point improvement over ontology-filtered EDC reflects a system-level comparison under a common LLM-based evaluation protocol. The complementary expert assessment focuses on samples from earlier scholarly and practitioner graphs rather than comparative baseline evaluation.

\subsection{Judge, Expert, and Sampling}
\label{sec:res_sampling}

Table~\ref{tab:sampling} summarizes one completed
run per sampling strategy. WCS, RCS, and SRS
yielded nominal margins below 5\% after 175,
200, and 275 reviewed triples, respectively.
WCS reached the nominal stopping threshold with fewer observations than RCS and SRS in this experiment. These descriptive results characterize the observed stopping behavior rather than establishing generalizable comparative sampling efficiency.

The sampling experiment used an earlier
abstract-derived graph containing 7{,}906 triples,
whereas the construction evaluation concerns the
integrated graph $G_0$. The populations differ,
and equivalence of the judging protocols and
correctness criteria could not be established.
Consequently, their acceptance rates are not
directly comparable.

Separately, a domain expert assessed 175 scholarly
and 199 practitioner triple records. The expert
accepted 124 scholarly (70.9\%) and 117 practitioner
(58.8\%) records, compared with 153 (87.4\%) and
171 (85.9\%), respectively, for the LLM judge.
Across all 374 records, the expert and LLM acceptance
rates were 64.4\% and 86.6\%, respectively,
representing a difference of 22.2 percentage points.
This discrepancy highlights the importance of
independent domain-expert validation.
\begin{table}[!t]
\caption{LLM acceptance rates and nominal Wald
margins on the earlier graph
containing 7{,}906 triples.}
\label{tab:sampling}
\centering
\footnotesize
\setlength{\tabcolsep}{4pt}
\begin{tabular}{@{}lrrr@{}}
\toprule
\textbf{Method} & \textbf{Triples} &
\textbf{Accepted} & \textbf{Margin} \\
\midrule
WCS (EIS-weighted) & 175 & 87.4\% & 4.91\% \\
RCS (uniform clusters) & 200 & 86.5\% & 4.74\% \\
SRS (uniform triples) & 275 & 77.1\% & 4.97\% \\
\bottomrule
\end{tabular}
\end{table}

\section{Discussion}
\label{sec:discussion}
\subsection{Shared Schema and Expert Validation}
Ontology filtering constrains entity extraction, while relation
canonicalization enables cross-source comparison. However,
coarse predicates may obscure contextual dependencies. For
example, representing the moderating effect of brand age on
consumer reactions using \rel{AssociatedWith} loses the
condition, whereas \rel{Causes} may overstate the evidence.
Preserving source passages facilitates verification and
helps identify errors propagated through alignment and
canonicalization.

EIS-weighted sampling prioritizes frequent and structurally
central entities, potentially underrepresenting rare concepts
(Table~\ref{tab:sampling}). Differences between automated
and expert assessments highlight the need for independent
validation. These sample-level acceptance rates cannot
establish graph-wide correctness.

\subsection{Implications and Generalizability}
Practitioners could use \textsc{AlignKG} to identify
scholarly evidence relevant to business decisions, while
researchers could examine practical observations that
motivate new hypotheses. 
These use cases motivate further evaluation in scholarly and practitioner workflows.

The separation of domain-specific semantic resources from
extraction, alignment, and validation mechanisms supports
potential adaptation to healthcare and cybersecurity.
Consistent with prior knowledge-infused learning research
\cite{kursuncu2020knowledge,padhi2024enhancing,garg2025just,khandelwal2024domain},
such adaptation requires domain-specific ontologies,
relation inventories, provenance constraints, and expert
validation. 
Future domain-specific evaluations can further establish the framework's transferability across knowledge-intensive applications.

\subsection{Limitations and Future Work}
The convenience sample of 318 abstracts and a single
practitioner collection limits representativeness.
Differences in publication periods and document lengths
further complicate comparisons. Future work should
evaluate temporally matched corpora, semantic alignment
beyond lexical overlap, and direction-sensitive relation
scoring. Independent expert assessment of proposed
cross-source links, including peripheral entities, and
comparisons across multiple annotators and baselines
would provide stronger evidence of integration quality.

\section{Conclusion}
\label{sec:conclusion}

This study introduces \textsc{AlignKG}, an ontology-guided framework for constructing and integrating knowledge graphs from scholarly and practitioner sources. The experimental results demonstrate that shared semantic constraints improve automated triple precision and enable the recovery of cross-source knowledge correspondences. 
Complementary domain-expert assessment provides an independent perspective on automated judgments, reinforcing the value of human expertise in domain-specific knowledge graph validation. 
Beyond marketing, the framework provides a foundation for integrating fragmented domain knowledge across communities. Future work will focus on evidence-grounded validation of novel cross-source relations, semantic alignment beyond lexical overlap, and adaptation to additional knowledge-intensive domains.
\section*{Acknowledgment}
We acknowledge support from Adobe Inc. for funding. Any opinions, conclusions or recommendations expressed in this paper are those of the authors and do not
necessarily reflect the views of Adobe Inc.

\IfFileExists{IEEEtran.bst}{\bibliographystyle{IEEEtran}}{\bibliographystyle{build_support/IEEEtran-standin}}
\bibliography{custom}

\end{document}